\documentclass[11pt]{article}
\usepackage[T1]{fontenc}
\usepackage[utf8]{inputenc}
\usepackage[a4paper,margin=2.5cm]{geometry}
\usepackage{lmodern,microtype,amsmath,amssymb,booktabs,graphicx,caption,xcolor}
\usepackage[round,authoryear]{natbib}
\usepackage[hidelinks,breaklinks]{hyperref}
\usepackage{doi}
\hypersetup{pdftitle={From Metals to Chips to Compute: Preregistered Tail Forecasts and Shock Cascades with a Topology-Conditioned Generative Model},pdfauthor={Jayabrata Bhaduri, Emre Yusuf}}
\graphicspath{{figures/}}
\newcommand{\code}[1]{\texttt{\small #1}}

\title{\textbf{From Metals to Chips to Compute: Preregistered Tail Forecasts and Shock Cascades with a Topology-Conditioned Generative Model}}
\author{Jayabrata Bhaduri\thanks{Corresponding author: \href{mailto:ceo@capa.cloud}{ceo@capa.cloud}} \and Emre Yusuf}
\date{CapaCloud Corp, Wyoming, USA\\[1ex]December 2026}

\begin{document}
\maketitle

\begin{abstract}
\noindent Price shocks in critical minerals, semiconductors and computing power are rare, heavy-tailed and possibly linked. We ask whether PHINN-2, a generative model that separates the size of a shock from its topological shape, forecasts them better than time-series foundation models and classical volatility models, and whether shocks in one asset class are followed by shocks in another. The hypotheses, data splits, scores and decision rules were registered before any model was fitted. We forecast 41 stocks, 10 commodities and 11 GPU spot-price indices 1, 5 and 20 trading days ahead and score 65,648 test forecasts with the threshold-weighted continuous ranked probability score. PHINN-2 scores lower (better) than TimesFM 3.0 in stocks ($-1.84\%$, 95\% interval $-2.56$ to $-1.16$) and commodities ($-1.71\%$, $-3.10$ to $-0.61$). The GPU result is inconclusive (Holm-adjusted $p=0.061$). The advantage is not specific to PHINN-2: GARCH, a heterogeneous autoregressive (HAR) model and an exponentially weighted volatility model also score better than TimesFM 3.0 in stocks and commodities, and PHINN-2 does not significantly beat the best validation benchmark in any class. None of twelve ablation tests supports a contribution from an individual component, topology included. In 2012--2026 data, stock shocks are 29\% more frequent than under independence in the five days after commodity shocks, against 5\% under a null without cross-class lags. The reverse effect is weaker and is not significant once February--June 2020 is left out. We detect no cascade to or from GPU prices. For tail risk at these horizons, current zero-shot foundation models do not replace simple volatility models, and structured generative models have yet to show that their structure is what helps.
\end{abstract}


\section{Introduction}

Semiconductors depend on metals, and computing power depends on semiconductors. Several of these links were tested in public between 2022 and 2026. The London Metal Exchange suspended nickel trading in March 2022 \citep{lme}. China restricted exports of gallium and germanium in 2023 \citep{mofcom} and of several rare earths in 2025 \citep{eprs}. In our data, silver futures fell by about 30\% in one day in January 2026. A firm that buys metals, holds chip stocks or rents graphics processing units (GPUs) wants to know two things about such events. How likely is a large move over the next few days or weeks? And does a shock in one of these markets raise the chance of a shock in the others?

Both questions are hard for the same reason: large moves are rare. Classical answers model volatility and attach a heavy tail \citep{bollerslev87,mcneilfrey}. Two newer lines of work propose something different. Time-series foundation models are pretrained on large collections of series and forecast new ones without retraining \citep{timesfm,chronos,chronos2}. Topology-conditioned generators instead build the shape of rare events into the model. PHINN conditions a flow-matching network on Betti curves and was reported to improve topological fidelity on financial, epidemiological and multi-modal data \citep{phinn}. Its successor, PHINN-2, draws the size of an event from an extreme-value model and its shape from a persistence skeleton \citep{phinn2dst}.

Evidence for either line in financial tails is limited. Fidelity to the topology of past events does not establish that forecasts of future events are better. Rare-event comparisons are also easy to get wrong. Scores restricted to observed extremes reward models that always predict disaster \citep{lerch}, tuning can favour the authors' own model, and overlapping windows make differences look more certain than they are.

This paper reports a preregistered comparison designed with these problems in mind. We adapt PHINN-2 to signed multi-asset returns and test it against eleven benchmarks on identical forecast origins in three asset classes: stocks tied to rare earths, semiconductors, their users and miners; commodities; and GPU compute. We then measure how shocks propagate between the classes. Our contributions are as follows.
\begin{enumerate}
\item A preregistered tail-forecasting comparison of a topology-conditioned generator, three foundation models and eight classical models, with all settings frozen before the test period was scored.
\item An extension of PHINN-2 with separate loss and gain tails, a $t$-copula across assets and a non-negative cascade matrix that can be read directly.
\item An analysis of shock cascades between stocks, commodities and GPU compute, using instruments that close at the same time and a null model that keeps volatility clustering and same-day dependence.
\item Negative results. PHINN-2 beats TimesFM 3.0 in two of three classes, but so do much simpler models, and none of its components passes an ablation test.
\end{enumerate}

\section{Related work}

\paragraph{The PHINN family.} \citet{phinn} introduced PHINN for rare-event generation. It reported large gains in topological fidelity and tail coverage similar to that of jump-diffusion models. \citet{phinneeg} proposed an extension to sleep electroencephalography (EEG), with performance figures that were projections and not results. In a later preregistered test on dream reports, topological features classified awakenings above chance but added no detectable information to spectral features \citep{dream}. PHINN-2 replaced Betti-curve conditioning with an extreme-value severity and a skeleton of peaks and troughs. In five held-out geomagnetic storms the skeleton improved forecasts over severity-only conditioning at one of two thresholds \citep{phinn2dst}. In a case study of Red Sea shipping, PHINN-2 did well on the one event outside its training data, but a severity-only variant was better on three earlier events \citep{ships}. The benefit of topology is therefore an open question, which is why we test it by ablation. Topological summaries of financial series have also been studied as descriptors of crashes \citep{gidea}.

\paragraph{Foundation models in finance.} \citet{goel} found that a fine-tuned TimesFM was competitive for value-at-risk on S\&P 100 stocks, while zero-shot use was not optimal. \citet{rahimikia} report that off-the-shelf models generally perform poorly on daily excess returns. \citet{cheung} shows that apparent directional skill of an adapted TimesFM can be a base-rate artefact. On simulated processes, \citet{ebrahim} find that neither TimesFM~3.0 nor classical methods dominate. Outside finance, scenario sets from TimesFM~3.0 tracked the median of a severe geomagnetic storm but had bands about five times wider than the observed range \citep{gannon}. We add a tail-focused, preregistered test of zero-shot use.

\paragraph{Volatility and contagion.} Simple volatility models are hard to beat \citep{hansenlunde}. We include GARCH models \citep{bollerslev86,gjr}, an extreme-value variant \citep{mcneilfrey} and a heterogeneous autoregressive (HAR) regression \citep{corsi}. Contagion has been measured by conditional value-at-risk \citep{covar}, variance spillovers \citep{dy} and mutually exciting processes \citep{hawkes,aitsahalia}. Higher correlation in crises may only reflect higher volatility \citep{forbes}, and markets that close at different hours create spurious lead-lag \citep{burns}. For rare earths, \citet{reboredo} study price spillovers between rare-earth stocks and other financial markets.

\section{Data and forecast task}

\subsection{Assets}

\textbf{Stocks} are 41 shares and exchange-traded funds in four groups: rare earths, semiconductors, users of magnets and chips (automobiles, defence, wind) and miners. \textbf{Commodities} are futures on copper, aluminium, gold, silver, platinum, palladium, WTI and Brent crude oil and US natural gas, and a London-listed nickel product. Both use daily adjusted closes from Yahoo Finance. We found no free daily series for rare-earth oxides, gallium or germanium. Rare-earth companies are shares and are never treated as commodities here.

\textbf{GPU compute} is represented by daily indices of Amazon Web Services (AWS) spot prices, one per GPU instance family, built from a public archive \citep{pauley}. Each index chains the mean log price change over the zone and instance pairs observed on both days, sampled at 16:00 New York time. Eleven families met the registered inclusion rule and nine have prices in the test period. These are one provider's prices and only a proxy for the market price of compute.

Futures returns on oil and gas roll days are replaced by the return of a matching fund. Isolated price spikes that reverse the next day are removed in four thinly traded series only. All cleaning rules were registered.

\subsection{Task and splits}

An origin is a New York trading day $t$. Using prices dated on or before $t$, each model forecasts the distribution of the cumulative log return $Y_{i,t,h}$ of asset $i$ over $h\in\{1,5,20\}$ trading days. For stocks and commodities, training windows end by December 2018, validation origins run from April 2019 to August 2021 and test origins from 3 January 2022 to 20 November 2026. For GPU compute the corresponding periods are up to December 2023, April to December 2024, and 1 April 2025 to 30 October 2026. At least 64 trading days separate the periods. In the test period every fitted model is re-estimated each January with its frozen settings.

Returns are standardised as $Z_{i,t,h}=Y_{i,t,h}/(\hat\sigma_{i,t}\sqrt h)$, where $\hat\sigma_{i,t}$ is the trailing 252-day standard deviation. A \emph{shock} is a value of $Z$ below the 2.5\% or above the 97.5\% quantile ($\ell_h$, $u_h$) of the pooled training values for that class and horizon. Table~\ref{tab:sample} gives the test sample. Shocks at 5 and 20 days overlap and cluster on dates, so the number of independent events is much smaller than the counts. GPU compute has very few.

\begin{table}[t]\centering
\caption{Test sample. Shocks are given for horizons of 1 / 5 / 20 days. Two GPU families met the inclusion rule but have no test-period prices.}\label{tab:sample}
\resizebox{\textwidth}{!}{\begin{tabular}{lrrrccc}
\toprule
Class & Series & Origins & Forecasts & Down-shocks & Up-shocks & Dates with a shock \\
\midrule
Stocks & 41 & 1,227 & 50,307 & 1,258 / 1,140 / 875 & 1,470 / 1,588 / 2,080 & 826 / 818 / 863 \\
Commodities & 10 & 1,227 & 12,270 & 275 / 226 / 86 & 365 / 484 / 596 & 365 / 392 / 403 \\
GPU compute & 9 & 414 & 3,071 & 24 / 7 / 0 & 54 / 29 / 14 & 42 / 21 / 14 \\
\bottomrule
\end{tabular}
}
\end{table}

\section{Models}

\subsection{PHINN-2 Finance}

PHINN-2 generates a forecast in three steps: how large the largest move will be, what shape the path will have, and a path consistent with both.

\paragraph{Signed severity.} Let $C_{i,t}(k)$ be the cumulative return $k$ days after $t$. The severity $S_{i,t}$ is the value of $C_{i,t}(k)$, $1\le k\le20$, with the largest absolute size, and keeps its sign. Its magnitude follows
\begin{equation}\label{eq:sev}
\log|S_{i,t}| = a_c+\mathbf b_c^\top\mathbf x_{i,t}+\gamma_c\log(1+h_{i,t})+\sum_{g}\Gamma_{g(i),g}\log(1+H_{g,t})+\varepsilon_{i,t},\qquad \gamma_c\ge0,\ \Gamma\ge0,
\end{equation}
where $c$ is the asset class and $g(i)$ the asset's group. The vector $\mathbf x_{i,t}$ holds past volatility over 1, 5, 22, 66 and 252 days, recent price falls, the VIX, market volatility and measures of group and panel stress. The variable $h_{i,t}$ is an exponentially decayed count of the asset's own recent shocks, and $H_{g,t}$ is its average over source group $g$. The \emph{cascade matrix} $\Gamma$ therefore shows how recent shocks in one group scale expected severity in another. It is estimated by ridge regression with sign constraints.

The scaled residuals $e^{\varepsilon}$ are pooled by class and sign. Their distribution is empirical up to the 90\% quantile and generalised Pareto (GPD) beyond it \citep{balkema,pickands}, so losses and gains have separate tails. A $t$-copula \citep{demarta} links the severities of all assets in a panel on the same date.

\paragraph{Topological skeleton.} Dividing a path by its severity gives a normalised path whose extreme equals one. We compute the zero-dimensional sublevel-set persistence \citep{edelsbrunner} of the negated path, including its starting point. The skeleton $K$ contains the main trough and up to four secondary troughs with persistence of at least 0.2, each described by its level, persistence and time. Persistence diagrams are stable under small perturbations of the path \citep{cohensteiner}. In a forecast, $K$ is drawn from training events of the same class and sign and of similar scaled severity.

\paragraph{Conditional flow.} The 20 daily increments, divided by severity, are mapped to a common marginal distribution with GPD tails. A flow-matching network \citep{lipman,liu} then transports Student-$t_5$ noise $\mathbf z_0$ to the transformed increments $\mathbf z_1$ by minimising
\begin{equation}
\mathbb E\,\rho\!\left(v_\theta(\mathbf z_\tau,\tau\,;\,\mathbf c,S,K)-(\mathbf z_1-\mathbf z_0)\right),\qquad \mathbf z_\tau=(1-\tau)\mathbf z_0+\tau\mathbf z_1 ,
\end{equation}
where $\rho$ is the Huber loss and $\mathbf c$ contains the last 40 daily returns of the asset and of the US stock market together with $\mathbf x_{i,t}$. A heavy-tailed base has a similar motivation to that in diffusion models \citep{pandey}. Generated paths are rescaled so that their extreme equals the drawn severity. The network never has to extrapolate in size, and the forecast can exceed the largest event on record.

\paragraph{Topology gate.} The skeleton of each generated path is compared with the $K$ it was conditioned on, using an upper bound on the bottleneck distance. Paths beyond a tolerance are redrawn at most twice. The tolerance is not allowed below a noise floor calibrated on training windows. In the test period 87\% of paths in the stock and commodity panel passed at the first draw, and 5--6\% still failed a check after the last redraw and were kept.

Each forecast uses 600 paths and each configuration is trained with three random seeds, whose scores are averaged. Appendix~\ref{app:impl} lists the settings.

\subsection{Benchmarks}

\textbf{Foundation models.} TimesFM~3.0 \citep{timesfm3card} and 2.5 \citep{timesfm}, and Chronos-3 \citep{chronos3card}, are used zero-shot on log prices with up to 1,024 days of context. The quantiles of the price level at step $h$ give those of the return directly. TimesFM provides only the 10\% to 90\% quantiles. We extend its tails with a Student-$t$ shape whose degrees of freedom are tuned on validation data. Chronos-3 returns quantiles from 0.1\% to 99.9\%, which need no extension.

\textbf{Classical models.} These are an exponentially weighted moving average (EWMA) of variance with normal returns; historical simulation; a block bootstrap; a jump-diffusion \citep{merton}; GARCH(1,1) and GJR-GARCH with Student-$t$ innovations \citep{bollerslev87,gjr}; GJR-GARCH with extreme-value tails \citep{mcneilfrey}; and ``HAR + bootstrap'', which scales bootstrapped training paths by a pooled volatility regression on the features of Equation~\eqref{eq:sev} without the cascade terms. The last one is a control. If PHINN-2 cannot beat it, its generative machinery adds nothing measurable to its volatility regression.

\subsection{Equal tuning}

Every model has its hyperparameters and one spread multiplier per class and horizon chosen on the validation period, by the sum of its CRPS and its threshold-weighted CRPS (defined below), each relative to EWMA. PHINN-2's options were its gate, shock decay time, skeleton threshold and training length. A change from its default had to improve the validation score by more than two standard errors across seeds. For stocks and commodities the default was kept. All choices were then frozen in a version-controlled file with code and data hashes, and the test period was scored once.

\section{Evaluation}

\paragraph{Primary score.} The continuous ranked probability score (CRPS) of a forecast $F$ for an outcome $z$ is $\mathbb E|X-z|-\tfrac12\mathbb E|X-X'|$ with $X,X'\sim F$ independent \citep{gneitingraftery}. To focus on shocks without conditioning on the outcome, we use its threshold-weighted form (twCRPS) with weight on both shock regions \citep{gneitingranjan}. This equals the CRPS after applying $v(x)=\min(x,\ell_h)+\max(x,u_h)$ to forecast and outcome. For each class, the mean score at each horizon is divided by that of the untuned EWMA model, and the three ratios are averaged. Differences are reported in percent of the EWMA score, and negative values favour PHINN-2.

\paragraph{Secondary measures.} We report the CRPS; coverage of the 1, 5, 95 and 99\% quantiles; the \citet{kupiec} and \citet{christoffersen} tests of the one-day 5\% value-at-risk; the ratio of realised to forecast expected shortfall; the area under the precision-recall curve (PR-AUC) for shock occurrence; and energy and variogram scores \citep{scheuerer} for joint outcomes.

\paragraph{Inference.} In the spirit of \citet{dm}, scores are averaged over assets on each origin date, and paired differences are resampled over dates with the stationary bootstrap \citep{politis}, using a mean block of 40 days and 5,000 draws. We report percentile intervals and a two-sided $p$-value from the centred bootstrap distribution. The two can disagree when the distribution is skewed; the registered decision uses $p$.

\paragraph{Registered hypotheses.} H1--H3 state that PHINN-2 has a lower twCRPS than TimesFM~3.0 in stocks, commodities and GPU compute. H4 repeats this against the benchmark with the best validation score in each class. H5 compares the full model with four ablations in each class: without the skeleton and gate, without GPD tails, without cross-asset inputs (market and peer stress, and the copula), and without the cascade term. H6 states that shocks in one class raise the later probability of shocks in another. \citet{holm} corrections are applied separately to H1--H3, H4 (3 tests) and H5 (12 tests), and H6 uses a 5\% false discovery rate \citep{bh}.

\paragraph{Shock cascades.}\label{sec:cascade} The cascade analysis covers 32 US-listed stocks and funds from the stock panel and nine commodity funds from January 2012 to November 2026, all closing at 16:00 New York time. GPU indices are added from 2022. Returns are filtered for the US market return and for GJR-GARCH volatility. Here a shock is an absolute filtered return above its own 97.5\% quantile. For source class $a$, target class $b$ and lag $l$, the excess co-occurrence is
\begin{equation}
E_{ab}(l)=\frac{\overline{x_a(t)\,x_b(t+l)}}{\bar x_a\,\bar x_b}-1 ,
\end{equation}
where $x_a(t)$ is the share of series in class $a$ with a shock on day $t$. We compare it with 1,000 simulated histories in which each class keeps its own lagged dynamics and whole days of residuals are resampled together. The null therefore retains volatility clustering and same-day dependence but has no cross-class lag. The registered tests cover lags 1 to 20 in every direction; we summarise them by the mean over days 1 to 5. We also fit a discrete-time Hawkes model and report tail dependence, $\Delta$CoVaR \citep{covar} and generalised variance spillovers \citep{pesaranshin,dy}.

\section{Forecasting results}

\subsection{Against TimesFM 3.0 and the best validation benchmark}

\begin{table}[t]\centering
\caption{Registered tests H1--H4. Differences are PHINN-2 minus the comparator, in percent of the EWMA score; negative values favour PHINN-2.}\label{tab:hyp}
\resizebox{\textwidth}{!}{\begin{tabular}{lllcccc}
\toprule
Test & Class & Comparator & Difference, \% (95\% interval) & $p$ & $p$ (Holm) & Supported \\
\midrule
H1 & Stocks & TimesFM 3.0 & $-1.84$ ($-2.56$, $-1.16$) & $<$0.001 & $<$0.001 & yes \\
H2 & Commodities & TimesFM 3.0 & $-1.71$ ($-3.10$, $-0.61$) & 0.010 & 0.020 & yes \\
H3 & GPU compute & TimesFM 3.0 & $-2.62$ ($-6.29$, $-0.31$) & 0.061 & 0.061 & no \\
\midrule
H4 & Stocks & HAR + bootstrap & $-0.18$ ($-0.42$, $+0.07$) & 0.153 & 0.306 & no \\
H4 & Commodities & TimesFM 2.5 & $-0.81$ ($-1.91$, $+0.52$) & 0.190 & 0.306 & no \\
H4 & GPU compute & TimesFM 3.0 & $-2.62$ ($-6.29$, $-0.31$) & 0.061 & 0.182 & no \\
\bottomrule
\end{tabular}
}
\end{table}

Table~\ref{tab:hyp} gives the main tests. H1 and H2 are supported. PHINN-2 has a lower tail score than TimesFM~3.0 in stocks and in commodities, and does better on 39 of 41 stocks and 7 of 10 commodities. H3 is not supported. The point estimate for GPU compute is the largest of the three, but leaving out the five most favourable dates reduces it from $-2.62\%$ to $-0.11\%$.

H4 is not supported in any class. Before the test period was scored, the best validation benchmarks were HAR for stocks, TimesFM~2.5 for commodities and TimesFM~3.0 for GPU compute. PHINN-2 has a lower score than each, but no difference is significant.

\subsection{All models}

\begin{table}[t]\centering
\caption{Test scores of all models (untuned EWMA $=1$, lower is better). The best model in each column is in bold. PHINN-2 is the mean of three seeds.}\label{tab:scores}
\resizebox{\textwidth}{!}{\begin{tabular}{lcccccc}
\toprule
 & \multicolumn{2}{c}{Stocks} & \multicolumn{2}{c}{Commodities} & \multicolumn{2}{c}{GPU compute} \\
\cmidrule(lr){2-3}\cmidrule(lr){4-5}\cmidrule(lr){6-7}
Model & twCRPS & CRPS & twCRPS & CRPS & twCRPS & CRPS \\
\midrule
\textbf{PHINN-2 Finance} & \textbf{0.9926} & 0.9974 & 0.9912 & 0.9988 & 0.9999 & 0.9046 \\
\midrule
TimesFM 3.0 & 1.0110 & 1.0228 & 1.0083 & 1.0217 & 1.0240 & \textbf{0.8444} \\
TimesFM 2.5 & 1.0092 & 1.0166 & 0.9992 & 1.0135 & 1.0009 & 0.8832 \\
Chronos-3 & 1.0319 & 1.0389 & 1.0193 & 1.0266 & 1.0233 & 0.8664 \\
\midrule
HAR + bootstrap & 0.9944 & \textbf{0.9966} & 0.9924 & \textbf{0.9984} & 2.5914 & 1.1366 \\
GARCH-$t$ & 0.9971 & 1.0002 & \textbf{0.9895} & 0.9989 & 1.0170 & 0.9796 \\
GJR-GARCH-$t$ & 0.9983 & 1.0001 & 0.9897 & 0.9995 & 1.0131 & 0.9829 \\
GJR-GARCH-EVT & 0.9986 & 0.9989 & 0.9900 & 0.9996 & 1.0286 & 0.9901 \\
EWMA normal & 0.9973 & 1.0003 & 0.9987 & 0.9993 & 1.0012 & 0.9856 \\
Block bootstrap & 0.9999 & 1.0114 & 1.0096 & 1.0131 & 1.0037 & 0.9946 \\
Historical simulation & 1.0030 & 1.0128 & 1.0092 & 1.0130 & 0.9997 & 1.0185 \\
Jump-diffusion & 1.0047 & 1.0101 & 1.0126 & 1.0167 & \textbf{0.9995} & 1.0016 \\
\bottomrule
\end{tabular}
}
\end{table}

\begin{figure}[t]\centering\includegraphics[width=\textwidth]{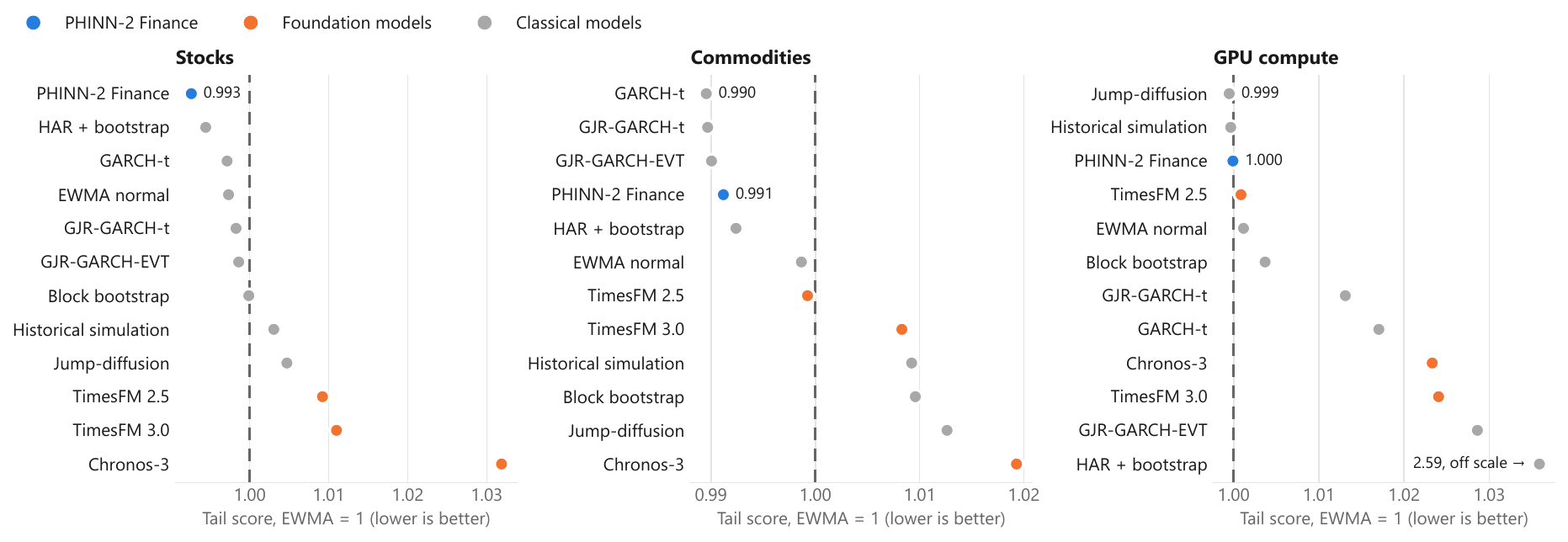}
\caption{Tail score (twCRPS) of each model. The dashed line marks the untuned EWMA model.}\label{fig:scores}\end{figure}

Table~\ref{tab:scores} and Figure~\ref{fig:scores} put the main result in context. In stocks, PHINN-2 ranks first of twelve models on tails, narrowly ahead of HAR, which is slightly better on the CRPS. In commodities the three GARCH models lead and PHINN-2 is fourth, with differences of 0.1 to 0.2\% that are well within sampling error. In GPU compute no model improves on EWMA by more than 0.05\% in the tails.

The foundation models rank low on tails in stocks and commodities. Table~\ref{tab:context} shows that beating TimesFM~3.0 there does not require PHINN-2: EWMA, GARCH-$t$ and HAR do so by similar margins. These comparisons were not registered. GPU compute differs. All three foundation models have a lower CRPS than the other models, and TimesFM~3.0 is better than PHINN-2 by 5.85\% (95\% interval 1.09 to 11.07). They appear to capture the ordinary dynamics of these slowly adjusted prices, but not their rare jumps.

\begin{table}[t]\centering
\caption{Simple models against TimesFM 3.0 on tails (exploratory). Computed with separate code and a circular block bootstrap (block 40), so the intervals in the first row differ slightly from Table~\ref{tab:hyp}. The $p$-values are not adjusted.}\label{tab:context}
\resizebox{\textwidth}{!}{\begin{tabular}{lcccc}
\toprule
 & \multicolumn{2}{c}{Stocks} & \multicolumn{2}{c}{Commodities} \\
\cmidrule(lr){2-3}\cmidrule(lr){4-5}
Difference & \% (95\% interval) & $p$ & \% (95\% interval) & $p$ \\
\midrule
PHINN-2 $-$ TimesFM 3.0 & $-1.84$ ($-2.47$, $-1.24$) & $<$0.001 & $-1.71$ ($-3.30$, $-0.49$) & 0.023 \\
EWMA $-$ TimesFM 3.0 & $-1.36$ ($-1.98$, $-0.72$) & $<$0.001 & $-0.96$ ($-1.71$, $-0.24$) & 0.012 \\
GARCH-$t$ $-$ TimesFM 3.0 & $-1.38$ ($-1.97$, $-0.82$) & $<$0.001 & $-1.87$ ($-3.48$, $-0.70$) & 0.013 \\
HAR $-$ TimesFM 3.0 & $-1.66$ ($-2.21$, $-1.15$) & $<$0.001 & $-1.59$ ($-2.83$, $-0.63$) & 0.008 \\
\bottomrule
\end{tabular}
}
\end{table}

\begin{figure}[t]\centering\includegraphics[width=\textwidth]{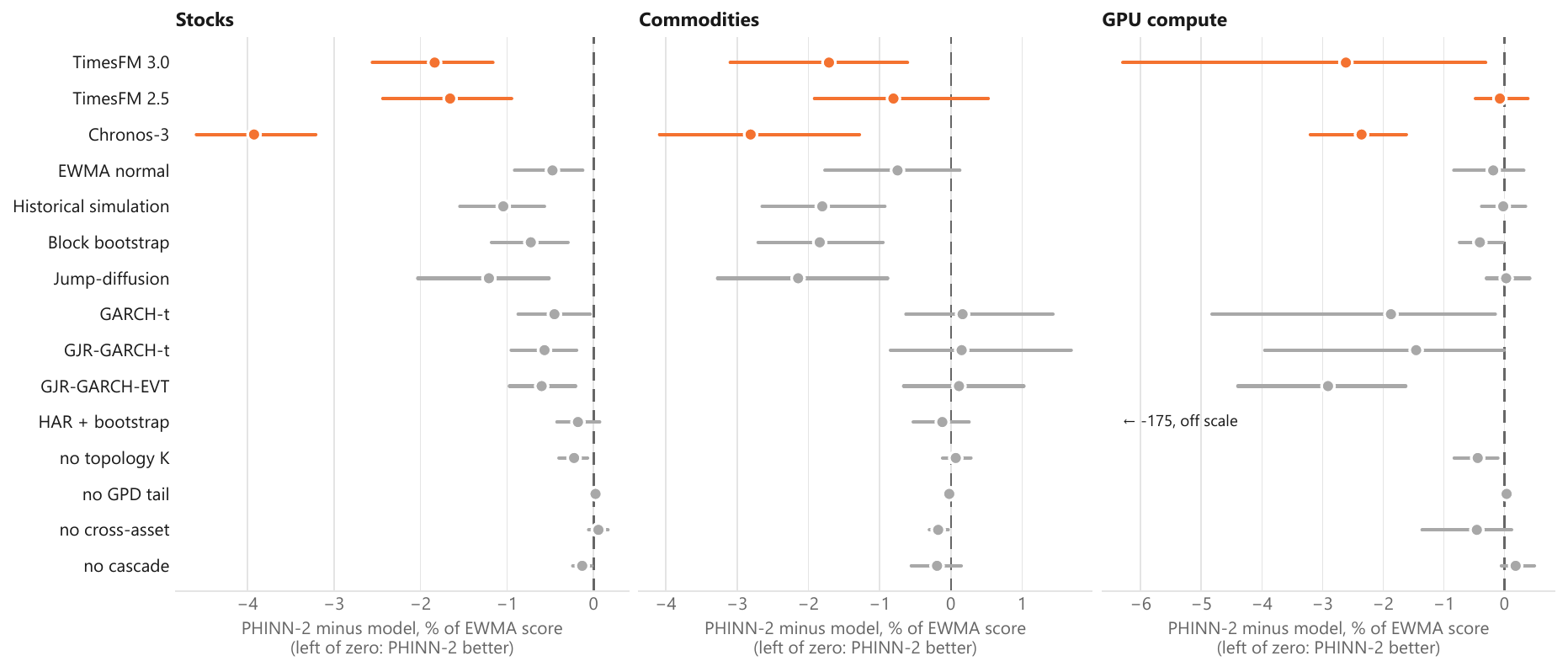}
\caption{PHINN-2 minus each benchmark and each ablation (last four rows), in percent of the EWMA score, with 95\% intervals.}\label{fig:diff}\end{figure}

\subsection{Calibration and shock detection}

\begin{table}[t]\centering
\caption{Calibration and shock detection. Coverage is the share of outcomes below the 1 / 5 / 95 / 99\% quantiles. Rejections count series for which the Kupiec / Christoffersen test of the one-day 5\% value-at-risk rejects at the 5\% level. Series with fewer than 200 test outcomes are not tested, which leaves 8 of the 11 GPU series. The expected shortfall (ES) ratio is realised over forecast, one day. PR-AUC is given for 1 / 5 / 20 days, and its value without skill is the base rate.}\label{tab:calib}
\resizebox{\textwidth}{!}{\begin{tabular}{lccccc}
\toprule
Model & Coverage, 1 day, \% & Coverage, 20 days, \% & Rejections & ES ratio & Shock PR-AUC \\
\midrule
\multicolumn{6}{l}{\emph{Stocks}} \\
\textbf{PHINN-2 Finance} & 0.9 / 4.6 / 95.0 / 99.0 & 0.6 / 5.6 / 93.3 / 98.2 & 6/1 of 41 & 1.00 & 0.048 / 0.041 / 0.037 \\
TimesFM 3.0 & 0.7 / 4.6 / 94.5 / 99.1 & 0.5 / 5.6 / 92.5 / 98.9 & 5/2 of 41 & 0.96 & 0.044 / 0.038 / 0.036 \\
TimesFM 2.5 & 0.7 / 3.8 / 95.5 / 99.2 & 0.3 / 4.1 / 93.2 / 99.0 & 22/5 of 41 & 0.96 & 0.040 / 0.036 / 0.035 \\
HAR + bootstrap & 0.6 / 3.3 / 96.5 / 99.3 & 0.5 / 4.6 / 94.3 / 98.7 & 32/4 of 41 & 0.98 & 0.054 / 0.045 / 0.037 \\
GARCH-$t$ & 0.9 / 4.7 / 95.5 / 99.2 & 1.4 / 7.2 / 93.8 / 98.4 & 5/5 of 41 & 0.99 & 0.046 / 0.039 / 0.037 \\
Shock base rate & & & & & 0.027 / 0.027 / 0.029 \\
\midrule
\multicolumn{6}{l}{\emph{Commodities}} \\
\textbf{PHINN-2 Finance} & 0.9 / 4.7 / 95.2 / 99.0 & 0.3 / 2.8 / 95.4 / 98.5 & 3/2 of 10 & 1.01 & 0.053 / 0.054 / 0.066 \\
TimesFM 3.0 & 0.4 / 4.8 / 94.3 / 99.4 & 0.2 / 4.8 / 93.5 / 99.0 & 2/0 of 10 & 0.88 & 0.064 / 0.059 / 0.045 \\
TimesFM 2.5 & 0.5 / 4.8 / 94.8 / 99.5 & 0.1 / 3.5 / 94.7 / 99.1 & 1/1 of 10 & 0.88 & 0.065 / 0.058 / 0.046 \\
HAR + bootstrap & 0.7 / 4.1 / 95.5 / 99.0 & 0.2 / 2.3 / 95.0 / 98.4 & 5/1 of 10 & 1.01 & 0.050 / 0.054 / 0.054 \\
GARCH-$t$ & 1.2 / 5.7 / 94.5 / 98.8 & 0.6 / 4.1 / 95.5 / 98.7 & 3/2 of 10 & 1.03 & 0.066 / 0.064 / 0.056 \\
Shock base rate & & & & & 0.026 / 0.029 / 0.028 \\
\midrule
\multicolumn{6}{l}{\emph{GPU compute}} \\
\textbf{PHINN-2 Finance} & 2.9 / 6.6 / 89.3 / 94.9 & 4.1 / 10.2 / 79.6 / 91.9 & 2/2 of 8 & 1.33 & 0.055 / 0.008 / 0.004 \\
TimesFM 3.0 & 3.4 / 6.0 / 93.0 / 95.8 & 8.2 / 13.3 / 76.5 / 82.4 & 2/2 of 8 & 1.40 & 0.038 / 0.014 / 0.002 \\
TimesFM 2.5 & 2.3 / 6.3 / 92.4 / 97.0 & 4.8 / 12.6 / 72.3 / 83.1 & 2/2 of 8 & 1.19 & 0.051 / 0.017 / 0.002 \\
HAR + bootstrap & 0.7 / 3.1 / 95.1 / 98.7 & 2.0 / 6.5 / 84.9 / 95.4 & 4/2 of 8 & 1.00 & 0.019 / 0.009 / 0.004 \\
GARCH-$t$ & 1.8 / 4.6 / 93.6 / 97.4 & 7.7 / 17.5 / 72.9 / 84.9 & 2/0 of 8 & 1.14 & 0.024 / 0.009 / 0.020 \\
Shock base rate & & & & & 0.013 / 0.006 / 0.002 \\
\bottomrule
\end{tabular}
}
\end{table}

PHINN-2's one-day quantiles are well calibrated in stocks and commodities (Table~\ref{tab:calib}). HAR is close in score but too cautious in the lower tail, and its value-at-risk is rejected for 32 of 41 stocks. Shock detection is weak for every model. At one day, PHINN-2's PR-AUC for stocks is 0.048 against a base rate of 0.027. These models describe how wide the distribution is and say little about which days will bring a shock.

For GPU compute, PHINN-2 is poorly calibrated at 20 days. Its 5\% to 95\% range contains 69\% of outcomes, and TimesFM~3.0's contains 63\%. On joint outcomes PHINN-2 offers no clear gain over the classical models coupled by a common $t$-copula (energy score 1.001 for both classes together, with EWMA at 1).

\subsection{Which components matter}

\begin{table}[t]\centering
\caption{Ablations (H5): full PHINN-2 minus the version without the named part. Negative values mean that the part helps. The $p$-values are Holm-adjusted over the twelve tests.}\label{tab:abl}
\resizebox{\textwidth}{!}{\begin{tabular}{lcccccc}
\toprule
 & \multicolumn{2}{c}{Stocks} & \multicolumn{2}{c}{Commodities} & \multicolumn{2}{c}{GPU compute} \\
\cmidrule(lr){2-3}\cmidrule(lr){4-5}\cmidrule(lr){6-7}
Removed part & Difference, \% & $p$ & Difference, \% & $p$ & Difference, \% & $p$ \\
\midrule
Topology skeleton & $-0.23$ ($-0.40$, $-0.07$) & 0.098 & $+0.07$ ($-0.12$, $+0.28$) & 1.000 & $-0.44$ ($-0.83$, $-0.11$) & 0.188 \\
GPD tails & $+0.02$ ($-0.01$, $+0.05$) & 0.910 & $-0.02$ ($-0.09$, $+0.05$) & 1.000 & $+0.03$ ($+0.00$, $+0.06$) & 0.198 \\
Cross-asset inputs & $+0.06$ ($-0.06$, $+0.17$) & 1.000 & $-0.18$ ($-0.30$, $-0.04$) & 0.101 & $-0.46$ ($-1.36$, $+0.12$) & 1.000 \\
Cascade term & $-0.13$ ($-0.24$, $-0.02$) & 0.191 & $-0.19$ ($-0.56$, $+0.14$) & 1.000 & $+0.18$ ($-0.05$, $+0.49$) & 1.000 \\
\bottomrule
\end{tabular}
}
\end{table}

No ablation passes the corrected test (Table~\ref{tab:abl}). The topology skeleton is the most consistent candidate. Before correction, its interval excludes zero in stocks and GPU compute, but its estimated effect in commodities is slightly harmful. The effects of all parts are below 0.5\%. The GPD tails have no measurable benefit, although the fitted shape parameters show heavier tails for losses (0.17 to 0.26) than for gains (0.04 to 0.19) in stocks and commodities. Taken with the near-tie with HAR, this suggests that most of PHINN-2's skill in these two classes comes from its volatility regression.

\subsection{Robustness}\label{sec:robust}

\begin{table}[t]\centering
\caption{Tail-score differences by period, PHINN-2 minus each foundation model. The GPU test period begins in 2025, so its first two blocks coincide.}\label{tab:periods}
\resizebox{\textwidth}{!}{\begin{tabular}{llccc}
\toprule
Origins & Against & Stocks & Commodities & GPU compute \\
\midrule
Full test period & TimesFM 3.0 & $-1.84$ ($-2.56$, $-1.16$) & $-1.71$ ($-3.10$, $-0.61$) & $-2.62$ ($-6.29$, $-0.31$) \\
 & TimesFM 2.5 & $-1.66$ ($-2.44$, $-0.95$) & $-0.81$ ($-1.91$, $+0.52$) & $-0.08$ ($-0.48$, $+0.39$) \\
 & Chronos-3 & $-3.92$ ($-4.59$, $-3.21$) & $-2.81$ ($-4.09$, $-1.28$) & $-2.36$ ($-3.20$, $-1.62$) \\
\midrule
After 30 Nov 2023 & TimesFM 3.0 & $-1.67$ ($-2.57$, $-0.85$) & $-1.90$ ($-4.20$, $-0.25$) & $-2.62$ ($-6.29$, $-0.31$) \\
 & TimesFM 2.5 & $-0.79$ ($-1.42$, $-0.19$) & $-0.58$ ($-2.15$, $+1.13$) & $-0.08$ ($-0.48$, $+0.39$) \\
 & Chronos-3 & $-3.18$ ($-4.09$, $-2.38$) & $-2.83$ ($-4.77$, $-0.70$) & $-2.36$ ($-3.20$, $-1.62$) \\
\midrule
After 30 Sep 2025 & TimesFM 3.0 & $-2.14$ ($-3.32$, $-0.85$) & $-3.71$ ($-8.92$, $+0.69$) & $-3.48$ ($-8.56$, $-0.24$) \\
 & TimesFM 2.5 & $-0.29$ ($-1.07$, $+0.49$) & $-0.32$ ($-4.16$, $+4.05$) & $+0.04$ ($-0.51$, $+0.68$) \\
 & Chronos-3 & $-3.45$ ($-5.06$, $-2.02$) & $-1.71$ ($-5.58$, $+3.05$) & $-2.10$ ($-3.29$, $-1.26$) \\
\bottomrule
\end{tabular}
}
\end{table}

\textbf{Training cutoffs.} Foundation models may have seen test-period prices in pretraining. The latest documented cutoff is November 2023 for TimesFM~3.0 \citep{timesfm3card} and 15 January 2025 for Chronos-3 \citep{chronos3card}. The stock and commodity results against TimesFM~3.0 hold after November 2023 (Table~\ref{tab:periods}). After September 2025 the stock result holds and the commodity interval includes zero. PHINN-2's advantage over TimesFM~2.5 in stocks shrinks in the later periods.

\textbf{Look-ahead.} We replaced all inputs after the forecast date with noise. The forecasts of PHINN-2 and all eight classical models did not change. Foundation models were checked by comparing forecasts made alone and in a batch. This test exposed a pitfall that others may meet. By default, the Chronos-3 library shares information between the series in a batch. Our batches contained later windows of the same assets, so forecasts could use future prices, and the validation score in the stock and commodity panel looked about 20\% better than that of any other model. We discarded those forecasts and disabled the option before the test period was scored.

\textbf{Inference and novelty.} A separate implementation of the scores with a circular block bootstrap gave the same differences, and the conclusions of H1--H3 hold for blocks of 20, 40 and 80 days. The three seeds differ by at most 0.0005 in stocks and commodities and 0.0023 in GPU compute. About 2\% of generated paths in the stock and commodity panel, and under 0.5\% in the GPU panel, are closer to a training path than the 1st percentile of real held-out paths. The registered failure limit was 5\%.

\section{Shock cascades}

\begin{table}[t]\centering
\caption{Lagged shock links between asset classes. Excess is the mean over days 1--5 of the co-occurrence above independence; Null is its mean over 1,000 simulated histories without cross-class lags. The $q$-values are adjusted for the false discovery rate within each sample. The mixed-closing-times row uses all 51 listings, including futures and foreign shares.}\label{tab:cascade}
\resizebox{\textwidth}{!}{\begin{tabular}{llccclcc}
\toprule
Sample & Direction & Excess, \% & Null, \% & $q$ & Lags with $q<0.05$ & Hawkes (null 95\%) & $q$ \\
\midrule
Main sample & Commodities $\to$ stocks & $29.4$ & $4.7$ & 0.002 & 1, 2, 3, 4, 5, 7, 10, 12 & 0.119 (0.064) & 0.002 \\
 & Stocks $\to$ commodities & $12.6$ & $1.8$ & 0.007 & 1, 3 & 0.096 (0.133) & 0.124 \\
95\% shock threshold & Commodities $\to$ stocks & $14.0$ & $3.7$ & $<$0.001 & 1, 2, 4, 7, 10 & 0.103 (0.067) & 0.014 \\
 & Stocks $\to$ commodities & $9.8$ & $1.4$ & $<$0.001 & 1, 3 & 0.152 (0.124) & 0.019 \\
99\% shock threshold & Commodities $\to$ stocks & $50.3$ & $4.6$ & 0.002 & 1, 2, 3, 4, 5, 6, 7, 10 & 0.085 (0.050) & 0.006 \\
 & Stocks $\to$ commodities & $14.1$ & $3.1$ & 0.111 & 11, 14 & 0.039 (0.173) & 0.363 \\
Without Feb--Jun 2020 & Commodities $\to$ stocks & $15.1$ & $2.7$ & 0.002 & 2, 10 & 0.079 (0.058) & 0.024 \\
 & Stocks $\to$ commodities & $6.7$ & $1.2$ & 0.123 & 1 & 0.068 (0.150) & 0.216 \\
Mixed closing times & Commodities $\to$ stocks & $27.7$ & $5.2$ & $<$0.001 & 1, 2, 3, 4, 5, 6, 7, 8, 9, 10, 11, 12 & 0.108 (0.058) & $<$0.001 \\
 & Stocks $\to$ commodities & $23.5$ & $2.1$ & $<$0.001 & 1, 2, 3, 4, 6, 7, 11 & 0.295 (0.136) & $<$0.001 \\
\midrule
With GPU, 2022--2026 & Commodities $\to$ GPU & $-13.2$ & $-0.4$ & 0.396 & none & 0.000 (0.157) & 0.919 \\
 & GPU $\to$ commodities & $6.0$ & $1.2$ & 0.628 & none & 0.049 (0.188) & 0.430 \\
 & GPU $\to$ stocks & $7.5$ & $1.1$ & 0.410 & none & 0.081 (0.121) & 0.270 \\
 & Stocks $\to$ GPU & $7.2$ & $0.1$ & 0.410 & none & 0.295 (0.286) & 0.144 \\
\bottomrule
\end{tabular}
}
\end{table}

\begin{figure}[t]\centering\includegraphics[width=\textwidth]{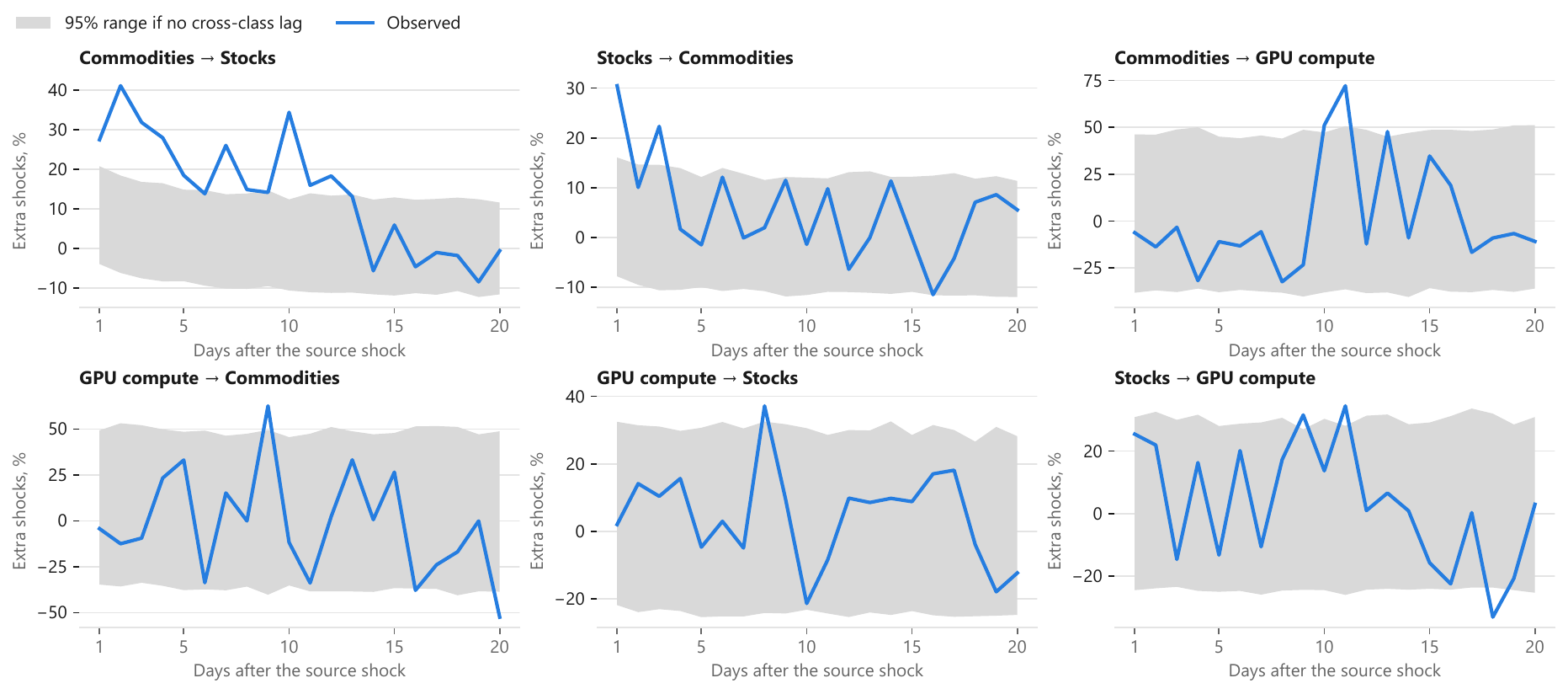}
\caption{Excess shocks in the second class after shocks in the first, by lag. The shaded band is the 95\% range of the null without cross-class lags. Panels with GPU compute use 2022--2026.}\label{fig:leadlag}\end{figure}

\paragraph{Between classes.} H6 is supported in both directions between stocks and commodities, but the evidence is unequal (Table~\ref{tab:cascade}, Figure~\ref{fig:leadlag}). In the five days after commodity shocks, stock shocks are 29\% more frequent than under independence, against 5\% under the null. This link holds at all three shock thresholds, in the Hawkes model and without the first Covid months, when it falls to 15\%. The link from stocks to commodities is 13\%. It fails in the Hawkes model, at the 99\% threshold and without February--June 2020. We regard it as mainly a feature of that episode.

No link to or from GPU compute is detected. That sample has 1,068 days, and the commodity-to-stock link is not significant in it either ($q=0.10$), so a moderate effect could be missed.

\paragraph{Most dependence is on the same day.} When the commodity average moves from its median to its worst 5\%, the 5\% quantile of the stock average falls by 0.22 (0.19 to 0.25) filtered units on the same day. On the next day the change is 0.02, with an interval from a fall of 0.11 to a rise of 0.02. Lower-tail dependence at the 5\% level is 0.20 between commodity funds, 0.11 between stocks and 0.09 across the two classes, against 0.05 under independence. It is 0.29 between GPU families and 0.06 between GPU indices and stocks.

\begin{figure}[t]\centering\includegraphics[width=.72\textwidth]{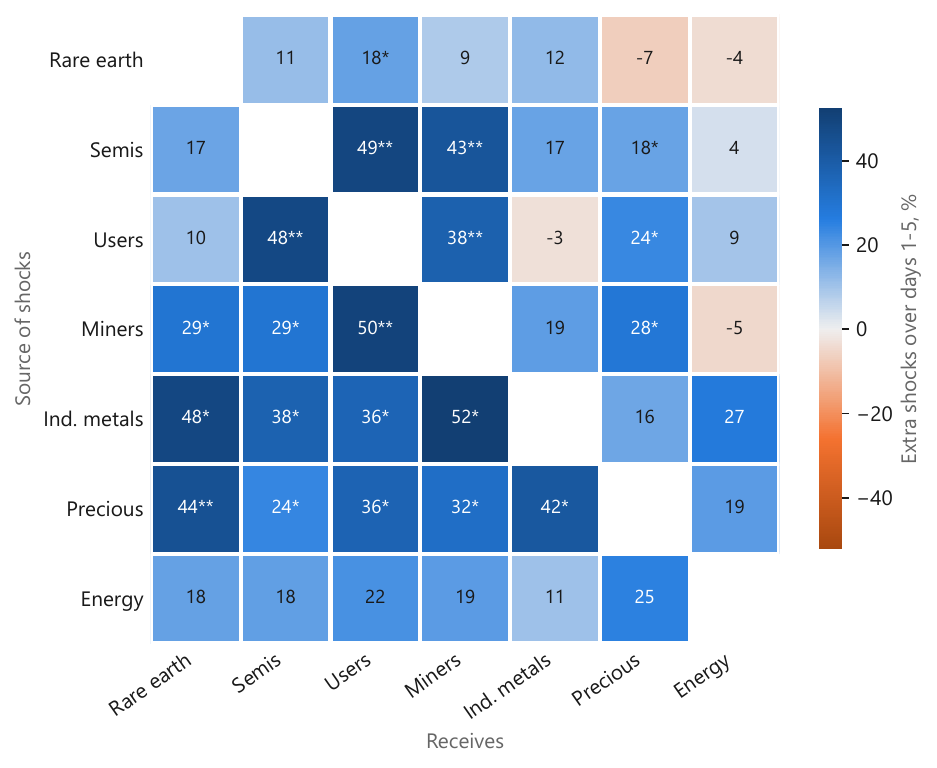}
\caption{Excess shocks over days 1--5 between groups, in percent. * passes the 5\% false discovery threshold; ** also passes without February--June 2020.}\label{fig:matrix}\end{figure}

\paragraph{Between groups.} Of 42 directed links between seven groups, 20 pass the false discovery threshold and six of these also pass without February--June 2020 (Figure~\ref{fig:matrix}): semiconductors to users and back, semiconductors to miners, users to miners, miners to users, and precious metals to rare-earth stocks. Only the pair of links between semiconductors and users also passes in the Hawkes model. Rare-earth stocks mostly receive shocks. Their one outgoing link, to users, does not survive without the Covid months.

\paragraph{Closing times.} When all listings are used regardless of closing time, the apparent effect of stocks on commodities almost doubles to 24\%, and 30 group links pass instead of 20. Part of this increase is the artefact described by \citet{burns}, since a shock after one market closes appears in it the next day.

\section{Discussion}

\paragraph{What the comparison shows.} The registered claim that PHINN-2 forecasts tails better than TimesFM~3.0 holds in stocks and commodities. On its own that statement would mislead. The margin is below 2\%, and a one-parameter volatility filter also beats TimesFM~3.0. The result says at least as much about zero-shot foundation models as about PHINN-2. It agrees with \citet{rahimikia} on returns, and with the finding of \citet{goel} that zero-shot use is not the best way to use TimesFM for value-at-risk. It also echoes \citet{hansenlunde}: two decades later, GARCH models still have the lowest tail scores in commodities.

\paragraph{What it says about topology.} The original PHINN was judged mainly on whether generated events have the right topology \citep{phinn}. We ask whether topology improves forecasts, and find small effects that do not survive correction. Across the domains studied so far the pattern is similar. Topological structure is present, but its added value over simpler descriptors is absent in sleep EEG \citep{dream}, unsettled in shipping \citep{ships} and modest in geomagnetic storms \citep{phinn2dst}. One reason may be the score. The skeleton describes the order and timing of moves within 20 days, whereas our primary score sees only three horizons. Applications that depend on the path, such as margin calls or barrier options, would be a fairer test and should be registered as such.

\paragraph{What the cascades mean.} The commodity-to-stock link is statistically sturdy but should not be read as a cause. A common source of news that reaches commodity markets first would produce the same pattern. The cascade term did not significantly improve forecasts either, so we have no evidence that the lagged link is useful for prediction beyond current volatility. For risk management, same-day joint losses are the larger concern.

\paragraph{Limitations.} (i) The data are historical. The protocol was registered before any model was fitted, but after the largest daily moves in the series had been seen during data cleaning, as it discloses. (ii) The stocks were chosen with today's knowledge, so failed companies are missing. This affects comparisons between models less than absolute statements. (iii) TimesFM's tails beyond the 10\% and 90\% quantiles are our extension. Part of its deficit may come from it, although TimesFM~3.0 also trails on the CRPS in stocks and commodities. Fine-tuning was not tested. (iv) The GPU data come from one provider and contain few shocks. PHINN-2's 20-day spread multiplier reached the lowest value allowed (0.5), a sign that the model fits these prices badly. HAR fails on them because prices are often flat. (v) The cascade null assumes stable dynamics over 2012--2026, and slow common changes in volatility could contribute to effects at longer lags. (vi) The developers of PHINN-2 ran the comparison. Registration and equal tuning reduce but do not remove the risk of bias, so independent replication is needed. (vii) We did not test trading profits, and nothing here is investment advice.

\section{Conclusion}

In a preregistered test, a topology-conditioned generative model forecast shocks in stocks and commodities slightly better than TimesFM~3.0, and not demonstrably better than simple volatility models. We could not show that any one of its components, topology included, is responsible for its performance. Commodity shocks are followed by more stock shocks for several days, the reverse link depends on the early Covid period, and we found no link with GPU compute prices. Two practical conclusions follow. Zero-shot foundation models should be compared with a GARCH or HAR model before they are used for tail risk. And generative models that claim an advantage from structure should show it by ablation on forecasts, not only by fidelity to past events.

\section*{Data and code availability}
The protocol is registered at \href{https://doi.org/10.5281/zenodo.25560429}{doi:10.5281/zenodo.25560429} \citep{prereg}. The record is public and access to the file is on request. The SHA-256 hash of the registered protocol is \code{8f556955\allowbreak e917a085\allowbreak 2656927e\allowbreak 7424e921\allowbreak 4a9fc921\allowbreak c17ac322\allowbreak e2987144\allowbreak 34081940}. AWS spot prices are available under a CC BY 4.0 licence \citep{pauley}. Yahoo Finance prices cannot be redistributed; a manifest of all input files with retrieval dates and hashes, the analysis code and the scores are available from the corresponding author on request.

\section*{Deviations from the registered protocol}
All deviations below were made before the test period was scored, except the last. (1)~Two unregistered PHINN-2 options were tried on validation data. They were not selected for stocks and commodities. They were selected for GPU compute, so the confirmatory GPU model uses the best setting among registered options only. The wider choice scored 1.0003 against 0.9999. (2)~PHINN-2 was tuned on every fifth validation origin in the stock and commodity panel. (3)~Chronos-3 was rerun with cross-series sharing disabled (Section~\ref{sec:robust}). (4)~The EWMA starting value was changed to remove a negligible look-ahead. (5)~Details left open by the protocol, including the smaller GPU network and the range of the spread multiplier, were fixed. (6)~After scoring, an error in the novelty check for constant prices was corrected. It uses validation data only and affects no forecast score.

\section*{Competing interests}
Both authors are affiliated with CapaCloud Corp, which develops PHINN-2 and rents out GPU computing capacity. The company therefore has an interest in both the model and one of the markets studied. No external funding was received.

\section*{Use of generative AI}
Claude (Anthropic), a large language model, was used under the authors' direction to draft the protocol, write and run the analysis code, prepare the figures and draft the manuscript. The authors take full responsibility for the content.

\bibliographystyle{plainnat}
\bibliography{refs}

\appendix
\section{Implementation details}\label{app:impl}

\begin{table}[h]\centering\small
\caption{Settings of PHINN-2 Finance.}
\begin{tabular}{lll}
\toprule
Setting & Stocks and commodities & GPU compute \\
\midrule
Shock threshold for $h$, $H$ (trailing std.\ dev.) & 2.5 & 2.5 \\
Shock decay half-life (days) & 5 & 5 \\
Training window (years, at most) & 20 & 20 \\
Ridge penalty & 10 & 10 \\
Skeleton: secondary troughs; min.\ persistence & 4; 0.2 & 4; 0.2 \\
Gate tolerance: minimum; noise-floor quantile & 0.25; 0.9 & 0.25; 0.9 \\
Base noise & Student-$t_5$ & Student-$t_5$ \\
Network: residual blocks; width & 3; 256 & 3; 128 \\
Training steps; batch size & 3,000; 4,096 & 800; 1,024 \\
Optimiser; peak learning rate & AdamW; 0.002 & AdamW; 0.002 \\
Integration steps & 8 & 8 \\
Spread multiplier at 1 / 5 / 20 days & stocks 1.12 / 0.93 / 1.00 & 0.93 / 0.65 / 0.50 \\
 & commodities 1.10 / 1.03 / 1.12 & \\
\bottomrule
\end{tabular}
\end{table}

The Hugging Face revisions are \code{297aa8f} (\path{google/timesfm-3.0-pytorch}), \code{1d95242} (\path{google/timesfm-2.5-200m-pytorch}) and \code{b65dbfd} (\path{amazon/chronos-3-base}). Contexts chosen on validation data were 1,024 days for all three models in stocks and commodities, and 512, 256 and 512 days respectively for GPU compute. TimesFM~3.0 was used for non-commercial research evaluation under its licence. All forecasts are represented by 400 equally weighted quantiles and scored by the same code.

\end{document}